\documentclass[11pt,a4paper]{article}
\usepackage[margin=1in]{geometry}
\usepackage{times}
\usepackage{amsmath,amssymb,amsfonts}
\usepackage{graphicx}
\usepackage{booktabs}
\usepackage{multirow}
\usepackage{array}
\usepackage{url}
\usepackage{hyperref}
\usepackage{xcolor}
\usepackage{float}
\usepackage{setspace}
\usepackage{titlesec}
\usepackage{caption}

\usepackage{tikz}
\usetikzlibrary{arrows.meta,positioning,calc,shapes.geometric,fit,backgrounds}

\definecolor{tealD}{HTML}{0F766E}
\definecolor{tealL}{HTML}{E6F4F1}
\definecolor{purpD}{HTML}{4C3FA3}
\definecolor{purpL}{HTML}{ECEAFB}
\definecolor{orgD}{HTML}{C2410C}
\definecolor{orgL}{HTML}{FFF1E6}
\definecolor{redD}{HTML}{B91C1C}
\definecolor{redL}{HTML}{FDECEC}
\definecolor{grnD}{HTML}{2F6B2F}
\definecolor{grnL}{HTML}{EAF5E6}

\tikzset{
  base/.style={rounded corners=5pt, thick, align=center, font=\small,
               inner sep=6pt, text width=6.4cm},
  teal/.style={base, draw=tealD, fill=tealL, text=tealD},
  purp/.style={base, draw=purpD, fill=purpL, text=purpD},
  orng/.style={base, draw=orgD,  fill=orgL,  text=orgD},
  redb/.style={base, draw=redD,  fill=redL,  text=redD},
  grnb/.style={base, draw=grnD,  fill=grnL,  text=grnD},
  arr/.style={-{Stealth[length=2.5mm]}, thick, black!85},
  darr/.style={-{Stealth[length=2.5mm]}, thick, black!80, dashed},
  hdr/.style={rounded corners=4pt, font=\small\bfseries, text=white,
              inner xsep=14pt, inner ysep=4pt}
}
\titleformat{\section}{\large\bfseries\color{black}}{\thesection}{1em}{}
\titleformat{\subsection}{\normalsize\bfseries\color{black}}{\thesubsection}{1em}{}
\title{\textbf{CGP: Physics Inspired Spatiotemporal Graph Forecasting of Monthly NO\(_2\) Across European Monitoring Stations}}

\author{Mahima Kumavat\thanks{Email: d24mahimak@iimidr.ac.in}~, Khushwant Pilaniwala \thanks{Email: pilaniwalakhushwant@gmail.com}~ and Aditya Maheshwari\thanks{Email: adityam@iimidr.ac.in} \\ {\small †Department of Chemical Engineering, Jadavpur University} \\ {\small *,‡ Operations Management and Quantitative Techniques Area, Indian Institute of Management Indore}}

\date{}
\begin{document}
\maketitle
 
\begin{abstract}
We propose Chronos-GNN-PINN (CGP), a novel hybrid fusion architecture that integrates a pretrained Chronos-Bolt-Tiny model, a Graph Attention Network (GAT), and Physics Informed Neural Network (PINN) principles. This model estimates monthly NO\(_2\) concentration for the next one, three, and six month horizons based on twelve month historical observation data from 25 European air quality monitoring stations. Within this framework, the frozen Chronos encoder identifies temporal variations within each station's data, while GAT learns the spatial dependencies among stations with correlated NO\(_2\) patterns. A cross attention mechanism integrates these two types of information to derive a learned residual correction for each month. This residual is then added to a physics inspired baseline derived from seasonal patterns and inter station graphs diffusion. We compared this model against eight other models and found that the CGP model achieved the lowest Mean Absolute Error (MAE) across all three forecast horizons, with 1.7406, 1.7540, and 1.9189 $\mu g/m^3$ respectively. Furthermore, an ablation study on the three month horizon demonstrated that removing the learned residual increased the MAE by 53.3\% (the most significant impact observed in our ablation study), whereas removing the physics informed loss resulted in a minor 0.5\% MAE increase. This framework provides a realistic, physics inspired solution for operational air quality forecasting at a continental scale and directly supports traffic management strategies, low emission zone planning, public health alerts and decarbonisation of road transport across Europe. Code and dataset are available here- \href{https://github.com/Khushwantpil/CHRONOS_GNN_PINNS_BHARATGEN}{link}.

\vspace{0.4cm}
\end{abstract}

\section{Introduction}
Precise forecasting of NO\(_2\) is critical for real time traffic management, enforcement of low emission zones, and strategic planning for decarbonisation within the transport sector \cite{Perez_Velasco2022-ok}. It is a major urban air pollutant primarily released through burning fuels, including road traffic, industrial activity, and power generation \cite{Lorente2019-ay, Restrepo2021-hj}. Increased NO\(_2\) concentrations are associated with respiratory health issues, diminished life expectancy, and adverse ecological effects \cite{Meng2021-hc, Jurado2020-ae}. Regulatory frameworks such as the European Union Ambient Air Quality Directive mandate continuous monitoring and reliable short to medium range forecasts to support public health alerts, traffic management, and long term emission reduction strategies. Considering that road transport constitutes around 35\% of urban NO\(_2\) emission in Europe \cite{Lorente2019-ay}, precise forecasting of NO\(_2\) is essential. 

Traditional forecasting models and classical machine learning frameworks have demonstrated limited capacity to capture the complex interplay of seasonal cycles, and heterogeneous spatial correlations that characterise continental scale air quality data \cite{Li2024-nw, Li2016-qw}. Deep learning methods, particularly recurrent and transformer based architectures, have improved temporal modelling \cite{Du2021-ng, Liu2023-gm}. However, many station level models don't explicitly capture pollutant transport, air diffusion and chemically driven interactions among monitoring locations \cite{Li2016-qw}. In contrast, purely physical law based chemical transport models are computationally expensive and often require extensive parameterisation that is difficult to calibrate at the dense spatial resolution of modern monitoring networks \cite{Huang2019-nw, Ryan2021-jb}.

Recent advances in timeseries foundation models have demonstrated strong zeroshot and few shot performance across domains. Such as Chronos \cite{Ansari2024-ge} and its efficient variants Chronos-Bolt \cite{Ruan2026-wi} model encode numerical sequences using quantisation and leverages transformer architecture initially developed for language modelling. Chronos offers powerful pretrained representations that generalise across diverse temporal domains. While these models excel at capturing long range temporal patterns and seasonality, they treat each series independently and therefore cannot exploit spatial correlations that are fundamental to atmospheric pollutant transport \cite{Ansari2025-iy, Arab2025-vp}. Our work keeps the powerful representations of Chronos-Bolt as a frozen feature extractor and augments them with explicit spatial and physical inductive biases. 

Meanwhile, graph neural network (GNNs) have been developed as an effective method to model spatial dependencies among irregularly distributed sensors \cite{Liang2023-jt, Liu2023-gm, Velickovic2017-zw}. Particularly Graph Attention Network (GAT \cite{Velickovic2017-zw}), have been successfully applied to traffic, meteorological, and air quality prediction tasks by modelling monitoring stations as nodes and constructing edges according to geographic distance and wind corridors. Attention mechanisms enable the network to assign adaptive value to neighbouring stations, capturing diverse spatial linkages that cannot be described by fixed distance kernels. However, most of the preceding GNN based air quality models are built on basic temporal modules and do not enhances this research area by pairing GAT spatial embeddings with state-of-the-art foundation model temporal features and a physics residual pathway.

\begin{figure}[p]
\centering
\resizebox{\textwidth}{!}{%
\begin{tikzpicture}[>=Stealth]

\draw[rounded corners=6pt, thick, tealD, fill=tealL] (-3.5,0) rectangle (3.5,-5.2);
\node[hdr, fill=tealD] at (0,0) {TEMPORAL INPUT};
\node[font=\small\bfseries, align=center] at (0,-0.8) {12-month context window};
\node[font=\scriptsize, align=center] at (0,-1.25) {per node, $\log 1\mathrm{p}(\mathrm{NO}_2)$};

\draw[tealD, dashed, rounded corners=4pt] (-3.2,-1.6) rectangle (3.2,-5.0);
\foreach \r in {0,1,2}{
  \foreach \c in {0,...,5}{
    \pgfmathtruncatemacro{\s}{mod(\r*7+\c*13,9)*9+12}
    \fill[tealD!\s!white] (-1.5+0.5*\c,-1.85-0.5*\r) rectangle ++(0.5,-0.5);
  }
}
\node[font=\scriptsize, anchor=east] at (-1.55,-2.1)  {Node 1};
\node[font=\scriptsize, anchor=east] at (-1.55,-2.6)  {Node 2};
\node[font=\scriptsize, anchor=east] at (-1.55,-3.1)  {Node N};
\node[font=\scriptsize] at (-1.25,-3.6) {t-11};
\node[font=\scriptsize] at (-0.25,-3.6) {$\cdots$};
\node[font=\scriptsize] at ( 0.75,-3.6) {t-2};
\node[font=\scriptsize] at ( 1.25,-3.6) {t-1};
\node[font=\scriptsize] at ( 1.75,-3.6) {t};
\node[font=\scriptsize] at (0,-4.05) {12 months};
\draw[|-|, thin] (-1.5,-3.85) -- (2.0,-3.85);
\shade[bottom color=tealD!10, top color=tealD] (2.35,-1.85) rectangle (2.55,-3.35);
\node[font=\tiny, anchor=west] at (2.55,-1.95) {High};
\node[font=\tiny, anchor=west] at (2.55,-3.25) {Low};

\draw[rounded corners=6pt, thick, purpD, fill=purpL] (5.5,0) rectangle (12.5,-5.2);
\node[hdr, fill=purpD] at (9,0) {SPATIAL INPUT};
\node[font=\small\bfseries, align=center] at (9,-0.8) {Monitoring station graph};
\node[font=\scriptsize, align=center] at (9,-1.25) {$\sim$25 nodes, geographic + correlation edges};
\draw[purpD, dashed, rounded corners=4pt] (5.8,-1.6) rectangle (12.2,-5.0);

\node[font=\scriptsize\bfseries] at (7.2,-1.95) {Europe Map};
\node[font=\scriptsize\bfseries] at (10.7,-1.95) {Graph Structure};
\draw[purpD!60, fill=white, rounded corners=3pt] (6.1,-2.2) rectangle (8.3,-4.7);
\foreach \x/\y in {6.6/-2.9,7.2/-2.6,7.7/-3.0,6.9/-3.5,7.5/-3.7,7.9/-4.1,6.5/-4.2,7.1/-4.3}
  \fill[purpD] (\x,\y) circle (1.6pt);

\coordinate (g1) at (9.4,-2.9);
\coordinate (g2) at (10.2,-2.5);
\coordinate (g3) at (11.1,-2.8);
\coordinate (g4) at (11.8,-2.5);
\coordinate (g5) at (9.8,-3.6);
\coordinate (g6) at (10.8,-3.5);
\coordinate (g7) at (11.7,-3.4);
\coordinate (g8) at (10.3,-4.4);
\coordinate (g9) at (11.4,-4.3);
\foreach \a/\b in {g1/g2,g2/g3,g3/g4,g1/g5,g2/g5,g2/g6,g3/g6,g3/g7,g4/g7,
                   g5/g6,g6/g7,g5/g8,g6/g8,g6/g9,g7/g9,g8/g9}
  \draw[purpD!70] (\a) -- (\b);
\foreach \n in {g1,g2,g3,g4,g5,g6,g7,g8,g9}
  \fill[purpD] (\n) circle (2.4pt);

\node[teal] (chronos) at (0,-6.6)
  {{\bfseries Chronos-Bolt-Tiny Encoder}\\[-1pt]{\scriptsize\itshape pretrained $\bullet$ frozen}\\[-1pt]{\scriptsize pooled embedding}};
\node[purp] (gat) at (9,-6.6)
  {{\bfseries GAT Spatial Tokenizer}\\[-1pt]{\scriptsize 2-layer Graph Attention Network}\\[-1pt]{\scriptsize per-node token}};

\node[teal, text width=6.8cm] (proj) at (0,-8.5)
  {{\bfseries Linear Projection + LayerNorm}\\[-1pt]{\scriptsize $\rightarrow$ Temporal Representation $(Q)$}};
\node[purp, text width=5.2cm] (spat) at (9,-8.5)
  {{\bfseries Spatial Representation $(K,V)$}};

\draw[arr] (0,-5.2) -- (chronos);
\draw[arr] (9,-5.2) -- (gat);
\draw[arr] (chronos) -- (proj);
\draw[arr] (gat) -- (spat);  
  
\node[orng, text width=6.6cm] (cross) at (4.5,-10.9)
  {{\bfseries Cross-Attention Fusion}\\[-1pt]{\scriptsize Query = chronos $(Q)$}\\[-1pt]{\scriptsize Key, Value = GAT tokens $(K,V)$}};
\draw[arr] (proj.south) -- ++(0,-0.5) -| ($(cross.north)+(-0.8,0)$);
\draw[arr] (spat.south) -- ++(0,-0.5) -| ($(cross.north)+(0.8,0)$);

\node[redb, text width=5cm] (head) at (4.5,-12.9)
  {{\bfseries Residual Head (MLP)}\\[-1pt]{\scriptsize learnt forecast correction}};
\draw[arr] (cross) -- (head);

\node[grnb, text width=3.2cm] (seas) at (-1.6,-13.1)
  {{\scriptsize\bfseries Seasonal Cycle}\\[-2pt]{\tiny annual periodicity}\\[2pt]
   \begin{tikzpicture}[scale=0.5]
     \draw[grnD, thick, domain=0:6.28, samples=40, smooth] plot (\x*0.55, {0.6*sin(deg(2*\x))});
     \draw[->, black!60] (0,-0.9) -- (0,0.9);
     \draw[->, black!60] (0,-0.9) -- (3.8,-0.9);
   \end{tikzpicture}\\[-2pt]{\tiny 0 \quad\quad 6 \quad\quad 12 months}};
\node[grnb, text width=3.2cm] (diff) at (10.6,-13.1)
  {{\scriptsize\bfseries Graph Diffusion $(\kappa)$}\\[-2pt]{\tiny spatial smoothing}\\[2pt]
   \begin{tikzpicture}[scale=0.5]
     \foreach \a in {0,60,...,300}{
       \draw[grnD!70] (0,0) -- (\a:1.2);
       \fill[grnD] (\a:1.2) circle (2pt);}
     \shade[inner color=grnD!70, outer color=grnL] (0,0) circle (0.5);
     \fill[grnD] (0,0) circle (3pt);
   \end{tikzpicture}};
\draw[darr] (seas.east) -- (head.west);
\draw[darr] (diff.west) -- (head.east);

\node[grnb, text width=11.6cm] (phys) at (4.5,-15.9)
  {\begin{minipage}{4.6cm}\centering
     {\bfseries Physics Rollout} {\scriptsize(per forecast step)}\\[-1pt]
     {\scriptsize Seasonal $+$ $\kappa\cdot$Diffusion}
   \end{minipage}\hfill
   \fbox{\small $c^{\,phys}_{t+1}=c^{\,phys}_{t}+\Delta t\left(s(t)-\kappa L c^{\,phys}_{t}\right)$}};
\draw[arr] (head) -- (phys);

\node[redb, text width=11.6cm] (pred) at (4.5,-18.0)
  {\begin{minipage}{4.6cm}\centering
     {\bfseries Prediction} {\scriptsize(per step)}\\[-1pt]
     {\scriptsize $=$ Physics $+$ Residual}
   \end{minipage}\hfill
   $\hat{c}_{t+1}=c^{\,phys}_{t+1}+r_{t+1}$};
\draw[arr] (phys) -- (pred);

\node[redb, text width=11.6cm] (loss) at (4.5,-20.7)
  {\begin{minipage}{4.2cm}\centering
     {\bfseries Training Objective}\\[-1pt]
     {\scriptsize L1 Loss $+$ $\lambda\cdot$PDE Residual}\\[-1pt]
     {\tiny $\lambda$ annealed over training}
   \end{minipage}\hfill
   \begin{minipage}{6.6cm}
   \[
   \begin{aligned}
   \mathcal{L} &= \frac{1}{NH}\sum_{i=1}^{N}\sum_{h=1}^{H}\left|\hat{c}_{i,t+h}-c_{i,t+h}\right|\\
   &\quad+\lambda\,\frac{1}{N(H-1)}\sum_{i=1}^{N}\sum_{h=1}^{H-1}\left|\mathcal{R}_{i,t+h}\right|
   \end{aligned}
   \]
   \end{minipage}};
\draw[arr] (pred) -- (loss);
\end{tikzpicture}%
}
\caption{The CGP: model architecture}
\label{fig:cgp_architecture}
\end{figure}
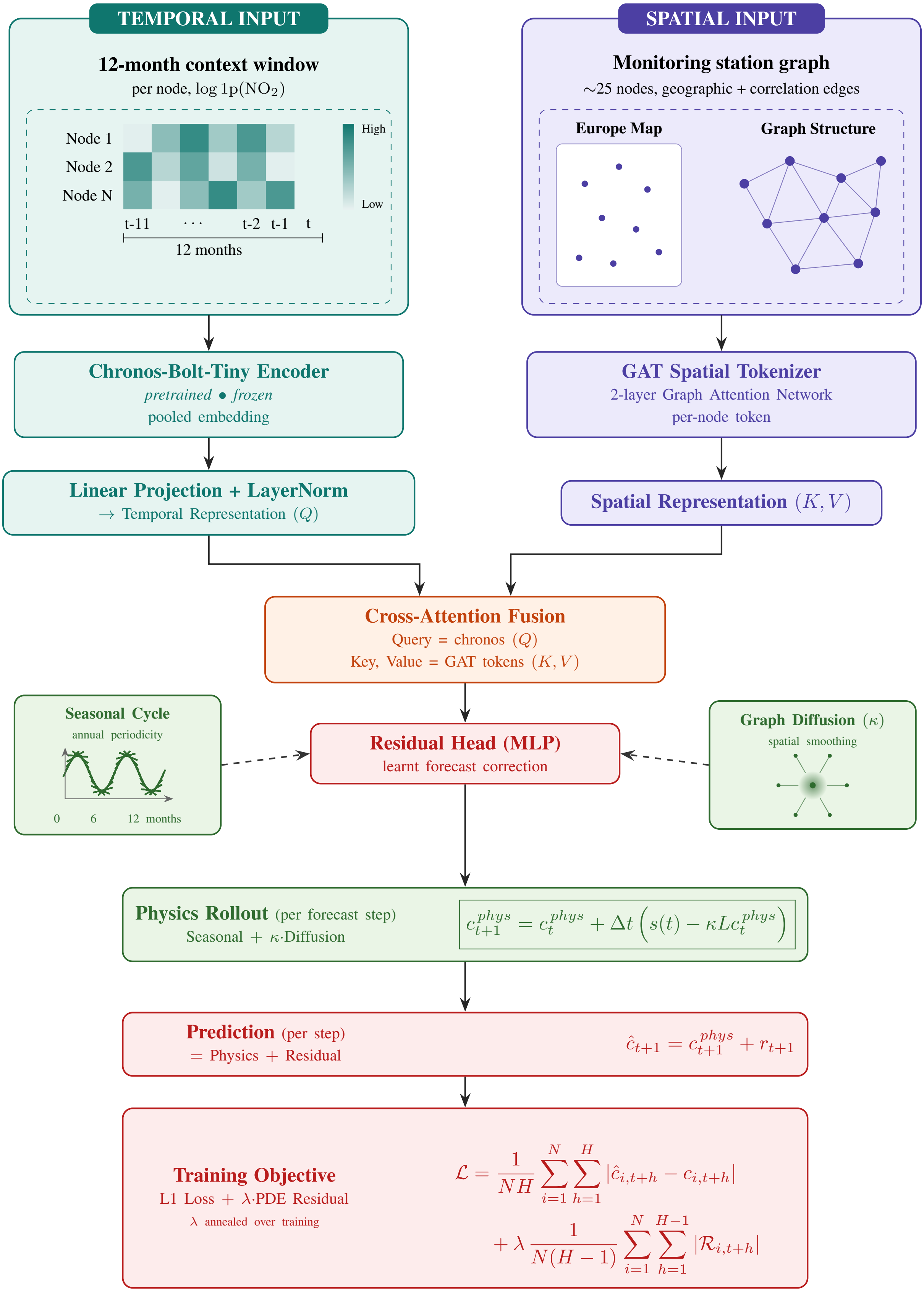

Physics Informed Neural Network (PINNs) models add the residual of the governing PDEs as a soft constraint in the loss function, this physics term lets the model stay physically consistent even when observational data are spare  \cite{Raissi2019-bs}. In atmospheric science, PINNs have been explored for advection diffusion equations and chemical kinetics \cite{Zucker2025-xh, Waqas2026-rl}. 

Although these qualities are complementary, a single architecture which leverages foundation model temporal features, adaptive graph attention, and physics inspired residual correction to forecast multihorizon NO\(_2\) remains underexplored. Here We propose Chronos-GNN-PINN (CGP), a physics inspired residual learning framework that uses Environment Agency monthly observation of NO\(_2\) concentration data. CGP model uses a pretrained timeseries model, Chronos-Bolt-Tiny, to read each location's past 12 months of data. This pretrained model is kept frozen and it embeds each node's own context window purely. These frozen embeddings are combined with information from nearby locations through a graph attention layer; which lets each point take context from its neighbours before producing the residual forcing term. The same graph diffusion, learned seasonal cycles physics prior and PDE residual loss. On 25 station NO\(_2\) forecasting task with 1, 3 and 6 month horizon, it gave the best result. The paper addresses the key difficulties of urban analytics and environmental planning in computation and expanding the field of spatio temporal deep learning architectures. Multi horizon forecasting is crucial for urban air quality management to enable spatial interventions such as the placement and dynamic management of Low Emission Zones (LEZs), municipal traffic rerouting schemes, and urban health exposure reduction. CGP can also be used to model continuous spatial interactions across monitoring networks while preserving seasonal background trends, offering actionable spatial insights for urban planners and environmental policymakers to align local transport decarbonisation strategies with EU Ambient Air Quality directives. 

The principal contributions of our study are as follows. 

\begin{enumerate}
   \item We propose a novel hybrid spatio temporal forecasting framework which addresses the aforementioned limitations.
   \item We propose a physics informed residual learning approach, where a lightweight multi layer perceptron predicts only the residual correction to a graph based diffusion baseline, thereby focusing model capacity on nonlinear dynamics that pure physical models cannot capture and improving the physical consistency of the final forecast.
   \item  We conduct a comprehensive evaluation on the European Environment Agency Air Quality dataset (from January 2015 to December 2023) across one, three, and six month forecasting horizons, demonstrating consistent superiority over Persistence, Climatology, and Chronos-Bolt zero-shot ,LSTM, PatchTST, GNN-GRU, TimesFM (zero shot), AirPhyNet-style baselines in MAE, RMSE and MAPE. 
\end{enumerate}

\section{Methodology}
\label{sec:methodology}
This section presents the overall design of the Chronos-GNN-PINN framework, beginning with the problem formulation, data preparation, temporal splitting, and then moving through the graph construction, spatial and temporal representation, and physics guided forecasting stages. Each component is describes in the order in which it is used , followed by training objective and evaluation method used to assess forecasting performance. 

\subsection{Problem Formulation}
\label{subsec:problem_formulation}
Let $c_i(t)$ denote the monthly NO\(_2\) concentration, measures in $\mu\mathrm{g\,m^{-3}}$, at monitoring station $i$, where $i=1, \ldots,N$ and $t=1,\ldots,T$. The study period contains 108 monthly observations from January 2015 to December 2023. The forecasting model uses the preceding $L=12$ months to predict the next $H$ months. The main configured experiment uses $H=3$; separate runs are performed for $H=1, 6$. The concentration is first transformed using the natural logarithm:
\begin{equation}
    q_i(t)=\log\left(1+c_i(t)\right).
    \label{eq:log_transform}
\end{equation}
For each station the transformed values are standardised using statistics calculated from the training period only:
\begin{equation}
    x_i(t)=
    \frac{q_i(t)-\mu_i}{\sigma_i+\varepsilon},
    \label{eq:standardization}
\end{equation}

where $\mu_i$ and $\sigma_i$ are the training period mean and standard deviation for station $i$, and $\varepsilon$ is a small constant for numerical stability. The same training statistics are applied to the validation and test periods. For a forecast origin $s$, the input and target are 
\begin{align}
    \mathbf{X}_s
    &=
    \left[x_i(s+\ell)\right]_{
        \ell=0,\ldots,L-1;\ i=1,\ldots,N}
    \in\mathbb{R}^{L\times N},
    \\
    \mathbf{Y}_s
    &=
    \left[x_i(s+L+h-1)\right]_{
        h=1,\ldots,H;\ i=1,\ldots,N}
    \in\mathbb{R}^{H\times N}.
\end{align}
The model predicts $\widehat{\mathbf{Y}}_s$ in standardised, log transformed space. Predicted values are converted back to concentration units for evaluation. 
\subsection{Data preparation and Temporal Splitting}
\label{subsec:data_preparation}
Monthly EEA observations are retained when the NO\(_2\) coverage value is at least $.75$ and the concentration is not missing. Stations with observations for at least $95\%$ of the 108 months are retained. In the saved run, this filtering leaves 1118 eligible stations. To select a geographically representative subset, K-means clustering with a target of 25 clusters is applied to station latitude and longitude, using \texttt{random\_state=42}. For each cluster, the available station nearest to its centroid is selected. The selected station series are arranged into a monthly time by station matrix. Remaining missing station month observations are filled by linear interpolating along the time dimension. The observations are divided chronologically into non overlapping training, validation and test periods: 72 months for training (January 2015 to December 2020), 18 months for validation (January 2021 to June 2022). Sliding windows are constructed independently within each period. For the twelve month context and three month horizon, this produces 58 training windows and four windows in each of the validation and test sets.  

\subsection{Monitoring Station Graph}
\label{subsec:graph_construction}
The selected stations from the nodes of an undirected graph $\mathcal{G}=(\mathcal{V},\mathcal{E})$. Let $(\phi_i,\lambda_i)$ denote the latitude and longitude of station $i$. The implementation computes Euclidean distance in latitude longitude degree coordinates:
\begin{equation}
    d_{ij}=
    \sqrt{(\phi_i-\phi_j)^2+(\lambda_i-\lambda_j)^2}.
    \label{eq:coordinate_distance}
\end{equation}
A geographic edge is created when $0<d_{ij}\leq r$, where $r=2^\circ$.
It's weight is 
\begin{equation}
    w^{\mathrm{geo}}_{ij}=
    \begin{cases}
        1-\dfrac{d_{ij}}{r}, & 0<d_{ij}\leq r,\\[5pt]
        0, & \text{otherwise}.
    \end{cases}
    \label{eq:geographic_weight}
\end{equation}

Pearson correlations are computed from the training period station series only. A correlation edge is added when the absolute correlation is at least $\tau=0.70$, provided the station pair is not already geographically connected. The combined symmetric edge weight matrix is 
\begin{equation}
    W_{ij}=
    \max\left(
        w^{\mathrm{geo}}_{ij},
        |\rho_{ij}|\,
        \mathbb{I}\left(|\rho_{ij}|\geq\tau,\ d_{ij}>r\right)
    \right),
    \qquad W_{ii}=0,
    \label{eq:combined_adjacency}
\end{equation}
Where $\rho_{ij}$ is the Pearson correlation and $\mathbb{I}(\cdot)$ is the indicator function. The row normalised adjacency used by the diffusion component is 
\begin{equation}
    A_{ij}=
    \frac{W_{ij}}{\displaystyle\sum_{k=1}^{N}W_{ik}+\varepsilon}.
    \label{eq:row_normalised_adjacency}
\end{equation}
In the saved run, the graph contains 25 nodes and 116 undirected correlation edges, with no geographic edges under the configured $2^\circ$ threshold. Thus, although the graph construction allows both edge types, only correlation edges occur in this run. Each node is described by three features: its training period mean log transformed concentration, latitude and longitude:
\begin{equation}
    \mathbf{u}_i=
    \left[
        \frac{1}{T_{\mathrm{tr}}}
        \sum_{t\in\mathcal{T}_{\mathrm{tr}}}q_i(t),
        \ \phi_i,\ \lambda_i
    \right].
    \label{eq:node_features}
\end{equation}
These features are standardised across the selected stations.

\subsection{Spatial Representation Using a Graph Attention Network}
\label{subsec:gat}
A two layer graph attention network (GAT) maps the node features $\mathbf{u}_i$ to spatial representations $\mathbf{g}_i\in\mathbb{R}^{128}$. At layer $\ell$, the attention logit for a connected pair $(i,j)$ is
\begin{equation}
    e_{ij}^{(\ell)}
    =
    \operatorname{LeakyReLU}
    \left(
        {\mathbf{a}^{(\ell)}}^\top
        \left[
            \mathbf{W}^{(\ell)}\mathbf{h}_i^{(\ell)}
            \,\Vert\,
            \mathbf{W}^{(\ell)}\mathbf{h}_j^{(\ell)}
        \right]
    \right),
\end{equation}
where $\Vert$ denotes concatenation. Attention coefficients and node
updates are
\begin{align}
    \alpha_{ij}^{(\ell)}
    &=
    \frac{\exp(e_{ij}^{(\ell)})}
    {\displaystyle\sum_{k\in\mathcal{N}(i)}
    \exp(e_{ik}^{(\ell)})},
    \\
    \mathbf{h}_i^{(\ell+1)}
    &=
    \operatorname{ELU}\left(
        \sum_{j\in\mathcal{N}(i)}
        \alpha_{ij}^{(\ell)}
        \mathbf{W}^{(\ell)}\mathbf{h}_j^{(\ell)}
    \right),
\end{align}
where $\mathcal{N}(i)$ denotes the graph neighbors of station $i$. The first GAT layer uses four attention heads, followed by a single head output layer. The graph connectivity is supplied to the GAT; the edge weights in $W$ are used in the diffusion component.

\subsection{Frozen Chronos Temporal Representation}
\label{subsec:chronos}

For each input window, a frozen Chronos-Bolt-Tiny encoder produces a temporal embedding for each station. The encoder receives the standardised, log transformed input series. If $f_{\mathrm{Chronos}}$ denotes the encoder and $\operatorname{Pool}$ denotes mean pooling over its patch/token dimension when required, the embedding is
\begin{equation}
    \mathbf{c}_i=
    \operatorname{Pool}\left(
        f_{\mathrm{Chronos}}
        \left[x_i(s),\ldots,x_i(s+L-1)\right]
    \right)
    \in\mathbb{R}^{256}.
    \label{eq:chronos_embedding}
\end{equation}
The Chronos encoder parameters are frozen during task specific training. A trainable projection maps the embedding to the model dimension:
\begin{equation}
    \widetilde{\mathbf{c}}_i
    =
    \operatorname{Dropout}\left[
    \operatorname{GELU}\left(
    \operatorname{LayerNorm}
    \left(\mathbf{W}_c\mathbf{c}_i+\mathbf{b}_c\right)
    \right)\right]
    \in\mathbb{R}^{128}.
    \label{eq:chronos_projection}
\end{equation}
A trainable embedding of the calendar month corresponding to the final input observation is added to each projected Chronos token.

\subsection{Temporal Spatial Cross Attention}
\label{subsec:cross_attention}
The projected Chronos embeddings act as queries, while the GAT representations of all stations act as keys and values. For attention head $a$, define
\begin{align}
    \mathbf{q}_{i}^{(a)}
    &=\widetilde{\mathbf{c}}_i\mathbf{W}_{Q}^{(a)},\\
    \mathbf{k}_{j}^{(a)}
    &=\mathbf{g}_j\mathbf{W}_{K}^{(a)},\\
    \mathbf{v}_{j}^{(a)}
    &=\mathbf{g}_j\mathbf{W}_{V}^{(a)}.
\end{align}
The attention weight from query station $i$ to spatial key station $j$ is
\begin{equation}
    \alpha_{ij}^{(a)}
    =
    \frac{
    \exp\left(
    {\mathbf{q}_{i}^{(a)}}^\top\mathbf{k}_{j}^{(a)}/\sqrt{d_a}
    \right)}
    {\displaystyle\sum_{j'=1}^{N}
    \exp\left(
    {\mathbf{q}_{i}^{(a)}}^\top\mathbf{k}_{j'}^{(a)}/\sqrt{d_a}
    \right)},
    \label{eq:cross_attention_weights}
\end{equation}
where $d_a$ is the dimension of an attention head. The attention outputs from the heads are concatenated and projected. The fused station representation includes a residual connection and layer normalisation:
\begin{equation}
    \mathbf{f}_i=
    \operatorname{LayerNorm}\left(
        \widetilde{\mathbf{c}}_i+
        \operatorname{MHA}
        (\widetilde{\mathbf{c}}_i,\mathbf{G},\mathbf{G})
    \right),
    \label{eq:fused_representation}
\end{equation}
where $\mathbf{G}=[\mathbf{g}_1,\ldots,\mathbf{g}_N]^\top$. The cross attention operates across station tokens; the GAT representations already encode information aggregated over graph neighbors.

\subsection{Seasonal Graph Diffusion Prior and Residual Forecast}
\label{subsec:diffusion_prior}

A learnable annual seasonal component is represented for each station using two harmonics:
\begin{equation}
    S_i(m)=
    \sum_{h=1}^{2}
    \left[
        a_{i,h}\cos\left(\frac{2\pi h m}{12}\right)
        +
        b_{i,h}\sin\left(\frac{2\pi h m}{12}\right)
    \right],
    \label{eq:seasonal_component}
\end{equation}
where $m\in\{0,\ldots,11\}$ is the calendar month index. Let $x_{0,i}$ be the final standardised log NO\(_2\) value in the context window, and let $m_0$ be its calendar month index. The initial deseasonalised anomaly is
\begin{equation}
    z_{0,i}=x_{0,i}-S_i(m_0).
\end{equation}
For forecast step $h=1,\ldots,H$, the anomaly is updated using the row normalised adjacency:
\begin{equation}
    \mathbf{z}_h
    =
    \mathbf{z}_{h-1}
    +\kappa\left(
        \mathbf{A}\mathbf{z}_{h-1}-\mathbf{z}_{h-1}
    \right),
    \label{eq:diffusion_rollout}
\end{equation}
where the learnt diffusion coefficient is constrained to $(0,0.5)$:
\begin{equation}
    \kappa=0.5\,\operatorname{sigmoid}(\theta).
\end{equation}
The graph diffusion prior is
\begin{equation}
    p_{h,i}=S_i(m_h)+z_{h,i},
    \label{eq:prior_prediction}
\end{equation}
where $m_h$ is the calendar month index at forecast step $h$. A trainable residual head maps each fused station representation to all $H$ forecast steps:
\begin{equation}
    \mathbf{r}_{i,1:H}=f_{\mathrm{res}}(\mathbf{f}_i),
    \label{eq:residual_prediction}
\end{equation}
where $f_{\mathrm{res}}$ is a two layer feed forward network with a GELU activation and dropout. The final prediction in standardised log NO\(_2\) space is
\begin{equation}
    \widehat{x}_{h,i}=p_{h,i}+r_{h,i}.
    \label{eq:final_prediction}
\end{equation}
The graph diffusion term is used as a physics inspired smoothness prior. It is not a validated atmospheric transport equation for NO\(_2\).
\subsection{Training Objective}
\label{subsec:training_objective}
The data fitting term is the mean absolute error (L1 loss) in standardised log NO\(_2\) space:
\begin{equation}
    \mathcal{L}_{\mathrm{data}}
    =
    \frac{1}{BHN}
    \sum_{b=1}^{B}
    \sum_{h=1}^{H}
    \sum_{i=1}^{N}
    \left|
        \widehat{x}_{b,h,i}-x_{b,h,i}
    \right|,
    \label{eq:data_loss}
\end{equation}
where $B$ is the batch size. Define the predicted deseasonalised anomaly as
\begin{equation}
    \widehat{z}_{b,h,i}
    =
    \widehat{x}_{b,h,i}-S_i(m_{b,h}),
\end{equation}
and initialize $\widehat{\mathbf{z}}_{b,0}$ from the final observed context value after subtracting its seasonal component. The diffusion consistency loss penalizes the difference between each predicted anomaly increment and the graph diffusion increment:
\begin{equation}
    \mathcal{L}_{\mathrm{diff}}
    =
    \operatorname{MSE}_{b,h,i}
    \left[
        \widehat{z}_{b,h,i}-\widehat{z}_{b,h-1,i},
        \ \kappa\left(
            \sum_{j=1}^{N}A_{ij}\widehat{z}_{b,h-1,j}
            -\widehat{z}_{b,h-1,i}
        \right)
    \right].
    \label{eq:diffusion_loss}
\end{equation}
The total loss is
\begin{equation}
    \mathcal{L}(e)
    =
    \mathcal{L}_{\mathrm{data}}
    +\lambda(e)\mathcal{L}_{\mathrm{diff}},
    \label{eq:total_loss}
\end{equation}
where $e$ is the epoch index and
\begin{equation}
    \lambda(e)=
    \lambda_0\left(2-\frac{e}{E-1}\right),
    \qquad \lambda_0=0.15,\quad E=50.
    \label{eq:lambda_schedule}
\end{equation}
Thus, the diffusion loss weight decreases linearly from $0.30$ to $0.15$ over training. The model is optimised using AdamW with a learning rate of $ {(5e{-4})}$ and weight decay of $1e{-5}$, together with a cosine learning rate schedule. The checkpoint with the lowest validation loss is retained. Chronos parameters are frozen; the projection, GAT, attention, seasonal, residual, and diffusion parameters are trainable.

\subsection{Baselines and Evaluation}
\label{subsec:evaluation}

The proposed model is compared with persistence, training mean climatology, and a zero-shot Chronos-Bolt-Tiny forecast. Predicted values are returned to concentration units
using
\begin{equation}
    \widehat{c}_{t,i}
    =
    \exp\left(
        \widehat{x}_{t,i}(\sigma_i+\varepsilon)+\mu_i
    \right)-1.
    \label{eq:inverse_transform}
\end{equation}
Negative predicted concentrations are clipped to zero. Performance is measured using mean absolute error (MAE), root mean squared error (RMSE), and mean absolute percentage error (MAPE):
\begin{align}
    \operatorname{MAE}
    &=
    \frac{1}{M}
    \sum_{j=1}^{M}|c_j-\widehat{c}_j|,
    \\
    \operatorname{RMSE}
    &=
    \sqrt{
    \frac{1}{M}
    \sum_{j=1}^{M}(c_j-\widehat{c}_j)^2
    },
    \\
    \operatorname{MAPE}
    &=
    \frac{100}{|\mathcal{I}|}
    \sum_{j\in\mathcal{I}}
    \left|
        \frac{c_j-\widehat{c}_j}{c_j}
    \right|,
    \qquad
    \mathcal{I}=
    \left\{j:c_j>0.02\ \mu\mathrm{g\,m^{-3}}\right\}.
\end{align}
MAPE excludes near zero observed concentrations. Model variability is assessed by repeating model initialisation and training over five random seeds while keeping the data split and graph fixed.

\section{Dataset and Experimental Setup}
This section describes the data used in this study and the experimental configuration adopted to evaluate the proposed model.

\subsection{Dataset preprocessing and Imputation}
The dataset consist of 108 consecutive months of NO\(_2\) observation ($\mu\text{g/m}^3$) spanning January 1, 2015 to December 1, 2023. Across the 2700 total station months ($25 \times 108$), a minor fraction of missing values (39 missing station months, $1.44\%$) were linearly interpolated along the temporal axis for each station. For numerical stability, concentrations are transformed using $x_{i}(t) = \log(1 + c_{i}(t))$. To prevent data leakage across temporal splits per station normalisation parameters (mean $\mu_i$ and standard deviation $\sigma_i$ of $\log(1 + c_i)$) were computed strictly on the training set (2015-2020) and applied to standardise the validation and test sets.

\subsection{Training and Optimisation Details}
The dataset spanning 108 monthly observation across $N=25$ representative monitoring stations and partitioned it chronologically into non overlapping slices to prevent temporal data leakage. we divide training period from Jan 2015 to Dec 2020, validation period from Jan 2021 to Jun 2021 to Jun 2022 and test period from July 2022 to Dec 2023. Because $\text{NO}_2$ concentrations exhibits strong positive skewness, raw measurements ($\mu\text{g/m}^3$) are transformed via $\tilde{y} = \log(1+y)$. During evaluation, predictions are mapped back to physical concentration units by the inverse transformation $\hat{y} = \exp(\hat{z} \cdot \sigma_{\text{train}} + \mu_{\text{train}}) - 1$. Sliding window of context length $T=12$ months and forecast horizons $H \in \{1, 3, 6\}$ months. Model is trained for $40$ epochs using the AdamW optimizer with an initial learning rate ($\text{learning rate} = 3 \times 10^{-4} $, $\text{weight decay} = 1 \times 10^{-5}$ with a batch size of 8 with cosine annealing learning rate decay, gradient clipping at 1.0 and automatic mixed precision on NVIDIA Tesla T4 GPU. The checkpoints with the lowest validation loss is retained.
 
\subsection{Baselines and Evaluation Metrics}
We benchmark the proposed CGP framework against eight solid baselines: Persistence (Repeats the most recent observation), Climatology (Predicts the long term monthly mean), Chronos-Bolt (Gives zero shot forecasting using pretrained Chronos model without fine tuning), Long Short Term Memory (A recurrent neural network, models sequential temporal dependencies; PatchTST (Patch based transformer architecture, captures both local temporal patterns and long range dependencies); GNN-GRU (Hybrid spatiotemporal model combines spatial correlations and temporal evolution); TimesFM (Pretrained timeseries foundation model) and AirPhyNet (Physics informed spatiotemporal model tailored to air quality data). Performance is assessed across one, three and six month horizons to evaluate both short term responsiveness and medium term stability using Mean Absolute Error (MAE), Root Mean Square Error (RMSE), and Mean Absolute Percentage Error (MAPE). Prior to getting these metrics, all log scale model outputs are mapped back through inverse transformation so that results are reported in the original physical concentration units ($\mu\text{g/m}^3$), where lower values denote superior predictive accuracy. 

\begin{figure}
    \centering
    \includegraphics[width=0.65\linewidth]{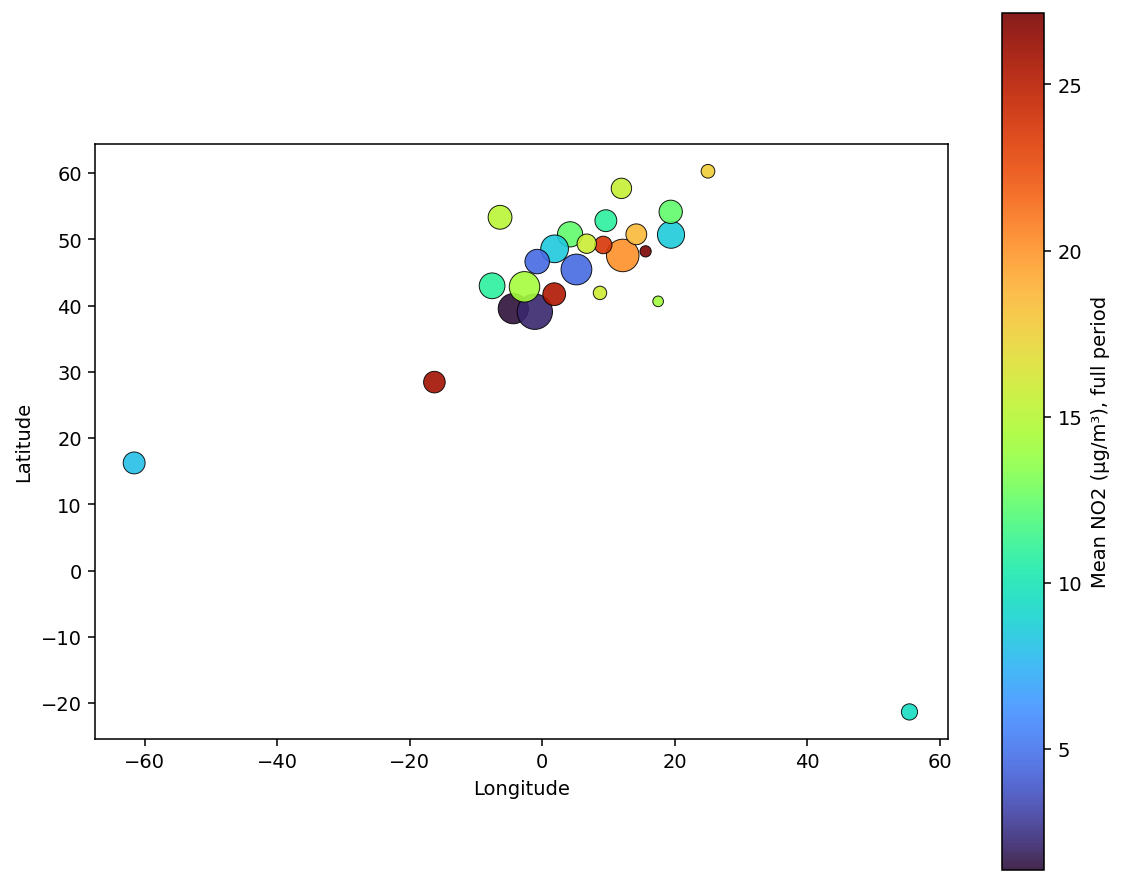}
    \caption{Spatial distribution of the 25 representative monitoring stations used in the study (bubble size proportional to mean NO\(_2\) concentration).}
    \label{fig:placeholder4}
\end{figure}

\section{Results}
Summery of quantitative performance at all horizon are given in Table \ref{tab:all months}. At the one month horizon, CGP model representing a substantial improvement by achieving an MAE of 1.7406, RMSE of 2.4766 and MAPE of 21.95\% over other baselines. At three month horizon, CGP attains an MAE of 1.7540 $\mu$g/m$^3$, and RMSE of 2.5262 $\mu$g/m$^3$, and a MAPE of 19.18\%, outperform all baselines. Similar trend holds for the six month horizon. where the proposed model records the lowest error across all three metrics and maintains a MAPE of 22.71\%. The zero shot Chronos-Bolt model already improves upon Persistence and Climatology, confirming the value of pretrained temporal representations; the addition of graph attention and physics residual correction yields a further marked reduction in error. These results indicate that the integration of spatial graph attention and physics residual correction is particularly beneficial for medium to long range forecasts, where pure temporal models tend to accumulate error.

\begin{table}[H]
\centering
\caption{Forecasting performance at the one, three, and six month horizon.}
\label{tab:all months}
\begin{tabular}{llccc}
\toprule
\textbf{Model} & \textbf{Horizon} & \textbf{MAE ($\mu$g/m$^3$)} & \textbf{RMSE ($\mu$g/m$^3$)} & \textbf{MAPE (\%)} \\
\midrule
\textbf{CGP} & \textbf{1} & \textbf{1.7406} & 
\textbf{2.4766} & \textbf{21.95} \\
Climatology & 1 & 4.4522 & 5.7062 & 53.31 \\
Persistence & 1 & 2.0687 & 2.9683 & 25.85 \\
LSTM                        & 1         & 1.8382 & 2.5982 & 22.91 \\
PatchTST                  & 1           & 1.7497 & 2.4872 & 22.73 \\
GNN-GRU                   & 1           & 2.0652 & 2.7171 & 22.70 \\
Chronos-Bolt (zero-shot) & 1 & 2.1518 & 2.9994 & 26.91 \\
TimesFM (zero-shot)        & 1          & 2.0890 & 2.8803 & 23.40 \\
AirPhyNet-style & 1  & 1.9752 & 2.6758 & 24.35 \\
\hline
\textbf{CGP} & 3 & \textbf{1.7540} & \textbf{2.5262} & \textbf{19.18} \\
Climatology & 3 & 4.3316 & 5.4128 & 38.67 \\
Persistence & 3 & 2.9121 & 4.1792 & 27.41 \\
LSTM     & 3 & 1.8624 & 2.5945 & 20.08 \\
PatchTST  & 3 & 1.9133 & 2.7079 & 19.24 \\
GNN-GRU  & 3 & 2.0984 & 2.7841 & 22.11 \\
Chronos Bolt (zero-shot) & 3 & 2.8848 & 4.0987 & 26.52 \\
TimesFM (zero-shot) & 3 & 2.6277 & 3.7449 & 25.20 \\
AirPhyNet-style & 3 & 2.3743 & 3.0906 & 26.22 \\

\hline

\textbf{CGP} & \textbf{6} & \textbf{1.9189} & 
\textbf{2.5088} & \textbf{22.71} \\
Climatology & 6 & 4.4452 & 5.7186 & 54.13 \\
Persistence & 6 & 3.2167 & 4.5240 & 30.35 \\
LSTM                     & 6           & 2.0762 & 2.7531 & 23.52 \\
PatchTST                 & 6           & 1.9311 & 2.7050 & 23.41 \\
GNN-GRU                  & 6           & 2.4949 & 3.3177 & 27.05 \\
Chronos-Bolt (zero-shot)   & 6         & 3.2179 & 4.6073 & 29.31 \\
TimesFM (zero-shot)          & 6       & 2.6727 & 3.5941 & 28.11 \\
AirPhyNet-style   & 6  & 2.6246 & 3.5892 & 26.47 \\
\bottomrule
\end{tabular}
\end{table}

\begin{figure}[H]
    \centering
    \includegraphics[width=1.0\linewidth]{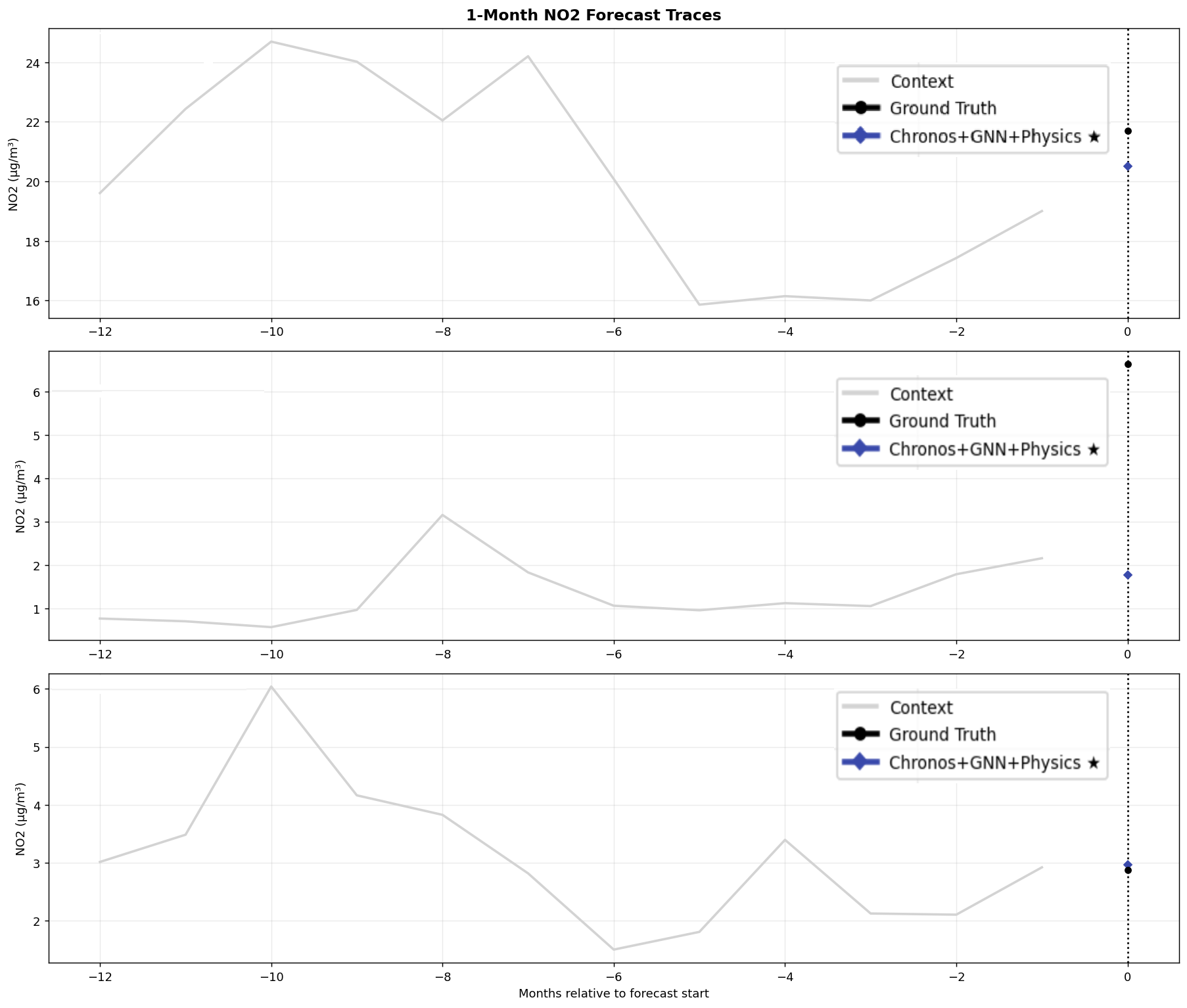}
    \caption{One Month NO\(_2\) Forecast Traces at representative stations. Grey lines show context as observed series; black dots = ground truth; blue dots = CGP predictions.}
    \label{fig:placeholder5}
\end{figure}

\begin{figure}[H]
    \centering
    \includegraphics[width=1.0\linewidth]{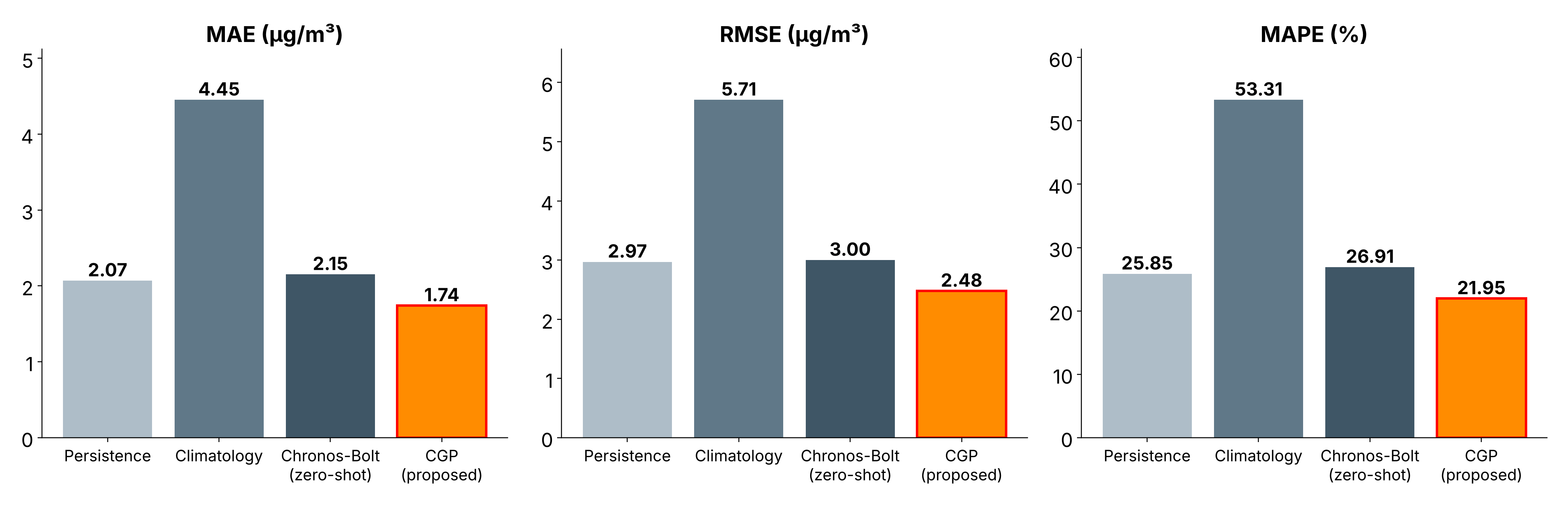}
    \caption{Forecasting performance of CGP for One month horizon across MAE, RMSE and MAPE; orange bars highlight the proposed model.}
    \label{fig:placeholder6}
\end{figure}

In the quarterly analysis, both zero shot Chronos and the seasonal graph diffusion reference were less precise than LSTM. CGP's integration of pretrained temporal characteristics with station network information to enhance the baseline let to a forecast error that was less than of LSTM. Discarding the Chronos encoder; reversed this order, whereas the removal of the diffusion consistency; penalty preserve it. These comparison emphasise the function of pretraining in CGP: the recent history of each station informs the model on how extensively to alter the forecast dictated by seasonal variations and interconnected network behaviours.

\begin{figure}[H]
    \centering
    \includegraphics[width=1.0\linewidth]{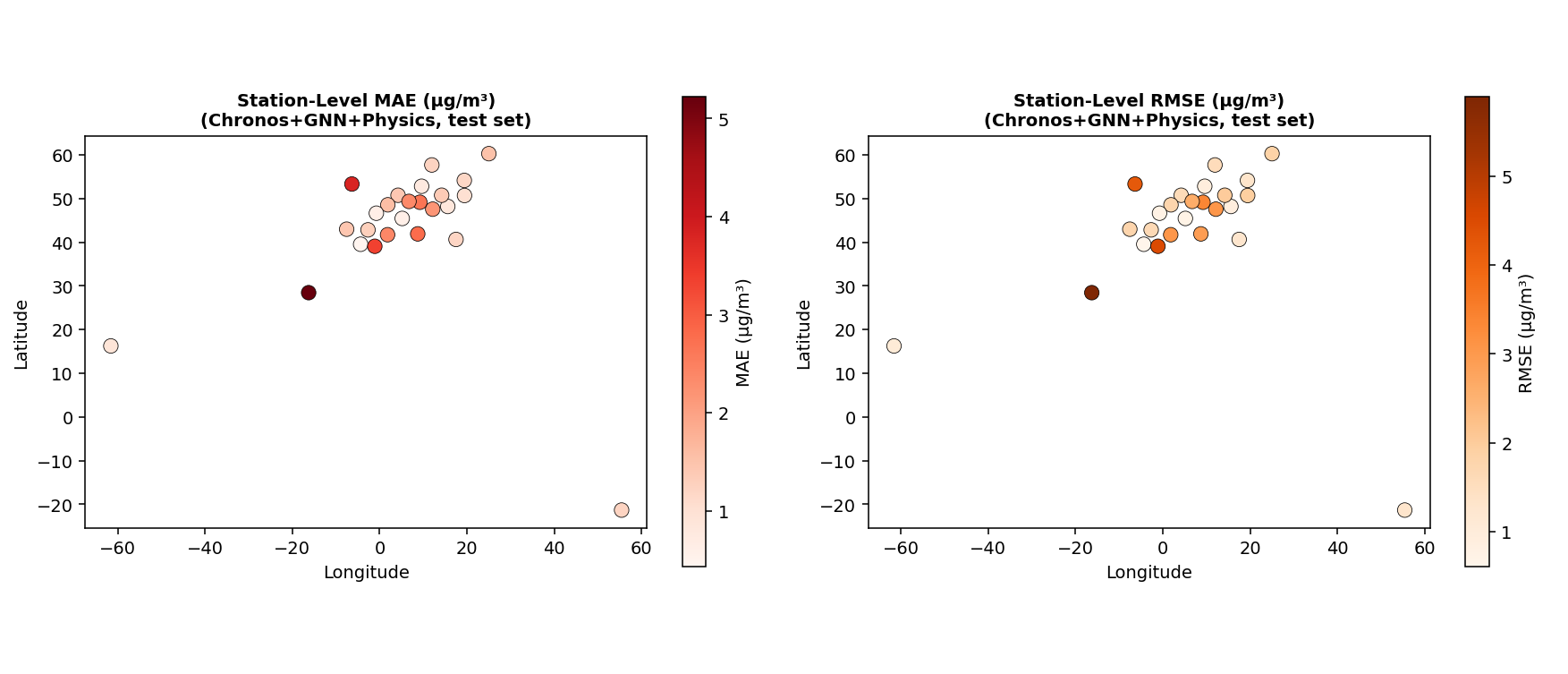}
    \caption{Station level error analysis of the proposed model.Left: station level MAE; right: station level RMSE on the test set}
    \label{fig:placeholder7}
\end{figure}

\section{Discussion}
The superior performance of CGP can be attributed to three complementary design choices (see table \ref{tab:ablation}).
\begin{table}[H]
\centering
\caption{Effect of removing each component (3 month horizon).}
\label{tab:ablation}
\resizebox{\linewidth}{!}{%
\begin{tabular}{lcccc}
\toprule
\textbf{Component removed} &
\textbf{$\Delta$MAE ($\mu$g/m$^3$)} &
\textbf{MAE} &
\textbf{RMSE} &
\textbf{MAPE (\%)} \\
\midrule
Residual correction & +0.9387 (+53.5\%) & 2.6927 & 3.8916 (+54.1\%) & 25.45 (+6.27 pts) \\
Chronos encoder     & +0.1478 (+8.4\%)  & 1.9018 & 2.6824 (+6.2\%)  & 21.76 (+2.58 pts) \\
Seasonality         & +0.0676 (+3.9\%)  & 1.8216 & 2.5899 (+2.5\%)  & 19.54 (+0.36 pts) \\
GAT                 & +0.0298 (+1.7\%)  & 1.7838 & 2.5486 (+0.9\%)  & 19.24 (+0.06 pts) \\
Graph diffusion     & +0.0207 (+1.2\%)  & 1.7747 & 2.5582 (+1.3\%)  & 19.33 (+0.15 pts) \\
Cross attention     & +0.0194 (+1.1\%)  & 1.7734 & 2.5556 (+1.2\%)  & 19.34 (+0.16 pts) \\
Physics (PDE) loss  & +0.0089 (+0.5\%)  & 1.7629 & 2.5403 (+0.6\%)  & 19.41 (+0.23 pts) \\
\bottomrule
\end{tabular}%
}
\end{table}

\subsection{Summary of findings}
CGP achieves the lowest MAE, RMSE and MAPE among all evaluated methods at one, three and six month horizon (Table \ref{tab:all months}). Against the Chronos-Bolt model, MAE falls by 19\% at one month, 39\% at three months and 40\% at six months. At one month CGP's MAE is 0.5\% compare to PatchTST while at three month it is 8.3\% and for six month it is 0.6\%. The gains over the trained baselines should therefore be read as consistent but modest.
\\
The ablation study (Table \ref{tab:ablation} shows that these gains are not evenly distributed across the architecture. The pretrained Chronos encoder, spatial and the residual formulation account for most of the effect, while the physics inspired components contribute much less. We discuss each below. 

\subsection{Contribution of individual components}
From the experiment we can see that the variant; after removing the learnt residual, produces by far the largest degradation (MAE $1.7540 \rightarrow 2.6927$, $+53.5\%$; RMSE $2.5262 \rightarrow 3.8916$; MAPE $19.18\% \rightarrow 25.45\%$). Without it, the forecast is seasonal and diffusion rollout alone. At three month horizon this variant is better than Persistence model (MAE 2.9121) and Chronos-Bolt model (MAE 2.8848), but clearly worse than every trained baseline in the Table \ref{tab:all months}. This demonstrates that the physics prior alone is a reasonable but insufficient forecaster and that the learnt correction is important.
When we remove Chronos encoder, the largest degradation among the learnt feature components (MAE $+8.4\%$, RMSE $+6.2\%$, MAPE $+2.58$ points). The resulting MAE (1.9018) is slightly above that of LSTM (1.8624) and close to PatchTST (1.9133). This implies that the frozen embedding is the primary factor contributing to CGP's superiority over the trained baselines. A potential explanation, which we have not yet investigated, is that a frozen encoder that has been pretrained on extensive corpora is advantageous when only 72 monthly training observations are accessible per station.

\begin{figure}[H]
    \centering
    \includegraphics[width=0.75\linewidth]{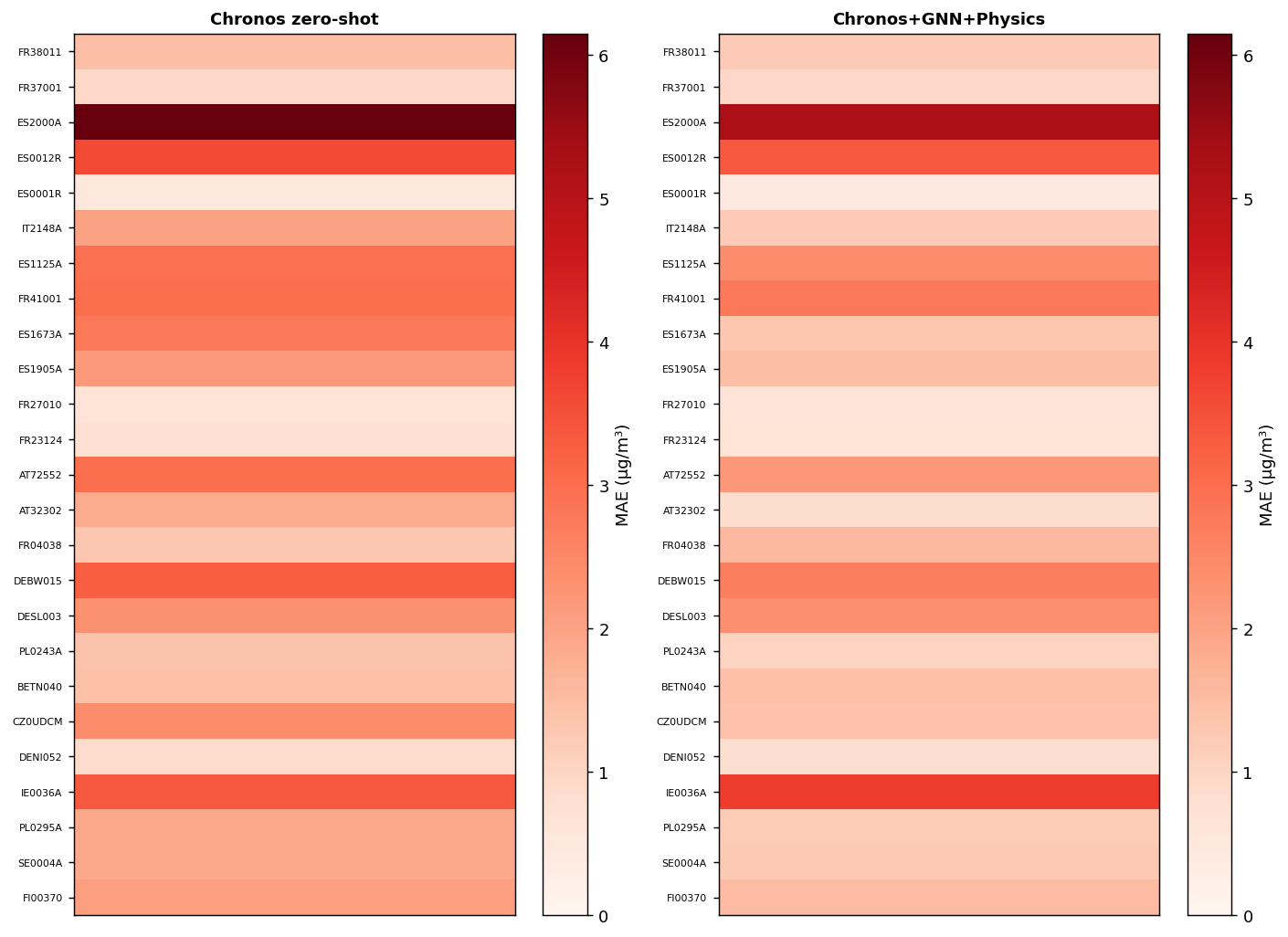}
    \caption{Station level MAE ($\mu g/m^3$) of the proposed CGP model. Left panel shows zero-shot Chronos performance; right panel shows the full hybrid model with physics informed residual correction.}
    \label{fig:station_heatmap}
\end{figure}

\begin{figure}[H]
    \centering
    \includegraphics[width=0.75\linewidth]{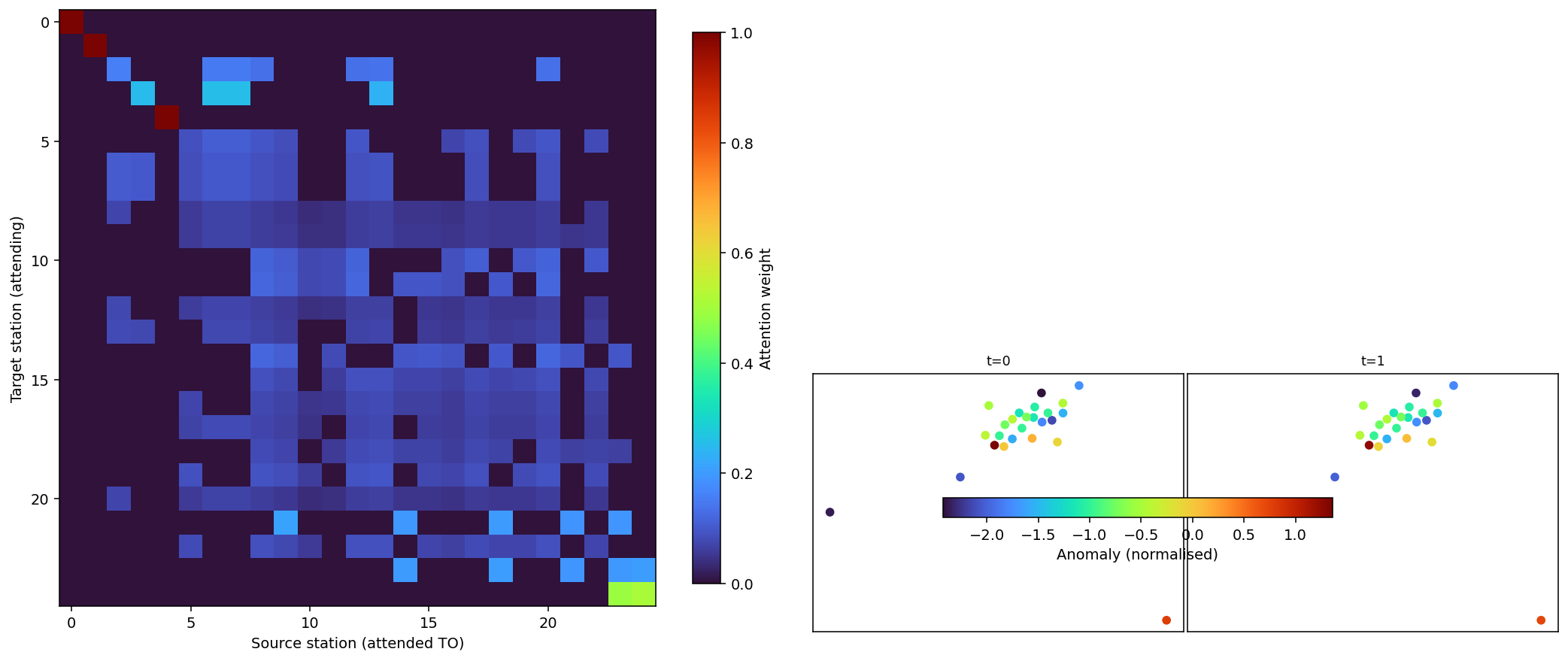}
    \caption{GAT attention patterns and diffusion visualisation. Left: target to source station attention heatmap; right: spatial diffusion of normalised NO\(_2\) anomalies over time.}
    \label{fig:placeholder8}
\end{figure}

\begin{figure}[H]
    \centering
    \includegraphics[width=0.75\linewidth]{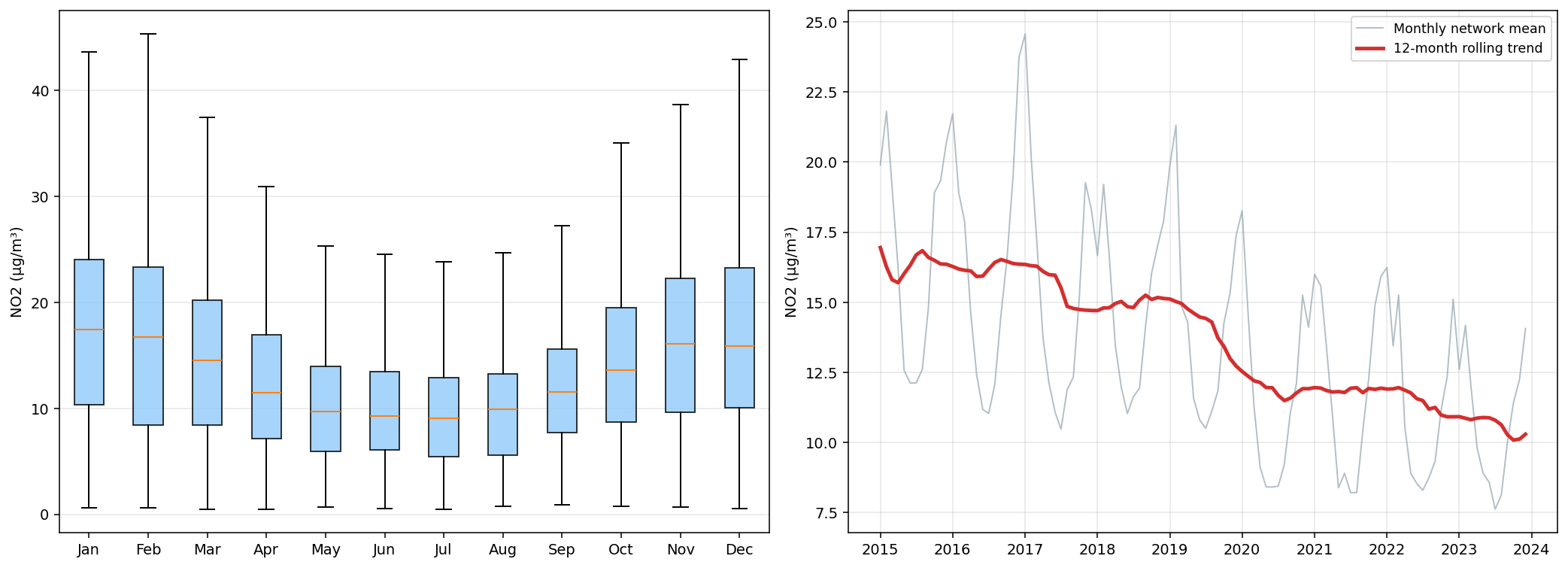}
    \caption{Seasonal variation (left) and long term trend (right) of monthly NO\(_2\) concentrations. Box plots show monthly median and inter quartile range; the red line shows the 12 month rolling mean}
    \label{fig:placeholder9}
\end{figure}

If we remove the seasonal term, it increases MAE by 3.9\% (1.8216), making it the most useful of the physics side components. This is consistent with the strong annual cycle in the data (Fig. \ref{fig:placeholder9}). Removing the GAT, the cross attention increases the MAE by only 1.7\%, 1.1\% and 1.2\% respectively. These differences are small relative to the differences between baselines in Table \ref{tab:all months}. The attention maps (Figs. \ref{fig:placeholder4} and \ref{fig:placeholder8}) show attention concentrated on a small number of source stations. This could reflect heterogeneous influence between stations, but we have not verified a physical interpretation, and concentrated attention can also arise when a few nodes act as a general purpose hubs. 

Removing the physics loss changes MAE by $0.5\%$ (1.7629), RMSE by $+0.6\%$ and MAPE by $+.23$ points. This is the lowest significant effect in ablation. Therefore we describe this model as a mild regulariser, and we do not claim it enforces physical consistency in a strict sense. The physics prior consists of a Laplacian smoothing and seasonal term, which is a macro scale simplification rather than a chemical transport model. CGP's MAE changes little between horizons ($1.7406 $\textrightarrow$  1.7540 $\textrightarrow$ 1.9189$), while the errors of Persistence ($2.0687 $\textrightarrow$ 2.9121 $\textrightarrow$ 3.2167$) and Chronos-Bolt ($2.1518 $\textrightarrow$ 2.8848 $\textrightarrow$ 3.2179$) grow substantially. This is consistent with the seasonal structure limiting error accumulation at longer horizons.
\\
Station level errors (Figs. \ref{fig:placeholder7} and \ref{fig:station_heatmap}) are not uniform. A small number of stations have clearly higher MAE (above about 4 $\mu g /m^3$ in Fig. \ref{fig:placeholder7}, including the station near $28^{\circ} N$, $16^{\circ}W$. The two isolated overseas nodes (Guadeloupe and Reunion), which connect to the graph only through correlation edges, show low errors, so isolation in the graph does not appear to explain the worst cases. Fig. \ref{fig:placeholder8} suggests that the improvement over Chronos is also not uniform across stations. Plausible causes includes local emission sources and differences in station type, but these remain hypotheses.
\\
The final forecast is the physics rollout plus a learning correction, so the size of the residual is a measure of where the simplified seasonal diffusion model fails. Large residual at a station may indicate unmodelled local causes, unexpected meteorological/chemistry shifts. We have not yet looked at residual in this way.

\section{Conclusion}
We have presented CGP, a hybrid physics inspired spatiotemporal framework for multi horizon NO\(_2\) concentration forecasting over European air quality monitoring networks. The model combines pretrained Chronos temporal embeddings, Graph Attention Network spatial representations and a residual physics based correction to outperform strong baselines on performance across one, three and six month horizon. The results show the utility of combining foundation model elements, adaptive graph learning and physical inductive bias for environmental forecasting tasks. The framework is modular and can be easily adapted to pollutants, geographic regions, and temporal resolutions, offering a practical pathway toward operational, physics inspired graph diffusion air quality prediction system. A practical contribution of CGP is that an analyst can be inspect both the seasonal graph diffusion baseline and the corrected forecast for each station. Two stations could have similar predicted NO\(_2\) concentrations for the coming quarter, yet one forecast may closely follow its expected seasonal trajectory, while the other reflects a substantial upward revision. For a monitoring agency, that distinction could inform two different planning decisions: where to maintain routine monitoring for persistently elevated concentrations and where to investigate an unexpected departure from the usual pattern. Future extensions could integrate real time traffic data and meteorological covariates to further improve short term NO\(_2\) forecasts for dynamic low emission sone activation and route optimisation systems, thereby supporting the European Green Deal and Zero Emission Vehicle targets.

\section{Acknowledgements}
The authors acknowledge the BharatGen project of the Department of Science and Technology (DST), Government of India, for providing the computational resources used in this study.
\bibliography{references}
\bibliographystyle{abbrv}

\section{Appendix}
\subsection{Error Metrics}
\begin{itemize}
    \item Mean Absolute Error (MAE) : This measures the average magnitude of errors between predicted and actual values, ignoring direction. It is computed as the mean absolute difference over the entire forecast horizon and all locations:  
\[
\text{MAE} = \frac{1}{NH}
    \sum_{h=1}^{H}
    \sum_{i=1}^{N}
    \left|
    \widehat{c}_{i,t+h}
    -
    c_{i,t+h}
    \right|.
\]
    \item Root Mean Square Error (RMSE) : RMSE is the square root of the average squared errors; it gives more weight to large errors. 
\[
\text{RMSE} = \sqrt{\frac{1}{NH}  \sum_{h=1}^{H}
    \sum_{i=1}^{N} (\widehat{c}_{i,t+h} - c_{i,t+h})^2}
\]
    \item Mean Absolute Percentage Error (MAPE) : It expresses error as a percentage of actual values (scale independent).
\[
\text{MAPE} = \frac{1}{NH} \sum_{h=1}^{H}
    \sum_{i=1}^{N} \left| \frac{\widehat{c}_{i,t+h} - c_{i,t+h}} {c_{i,t+h}} \right| \times 100
\]
\end{itemize}

\subsection{Ablation Studies}
The ablation study results in the Tables \ref{tab:ablation_study} and \ref{tab:delta_mae} demonstrate the relative contribution of each component to the proposed model. The full model achieves an MAE of $1.7540~ \mu g/m^3$, an RMSE of $2.5262 ~\mu g/m^3$, and a MAPE of $19.18\%$. Removing the Chronos module produces a noticeable degradation, increasing the MAE by $8.4\%$, which highlights the importance of its temporal representation capability. Similarly, removing seasonality increases the MAE by $3.9\%$, indicating that explicit seasonal information contributes meaningfully to forecasting performance. The removal of GAT, Cross Attention and Graph Diffusion results in relatively smaller MAE increases of $1.7\%$, $1.1\%$, and $1.2\%$, respectively, confirming that these components provide complementary spatial and spatiotemporal information. In contrast, removing the residual connection causes the highest performance deterioration, with MAE increasing from $1.7540$ to $2.6927$ $\mu g/m^3$ ($+53.5\%$) and RMSE increasing from $2.5262$ to $3.8916$ $\mu g/m^3$, demonstrating its critical role in maintaining stable information propagation and accurate predictions. Also removing the Physics Loss MAE in increasing from $1.7540$ to $1.7629~\mu$g/m$^3$ ($+0.5\%$) and RMSE from $2.5262$ to $2.5403~\mu$g/m$^3$, and increasing MAPE from $19.18\%$ to $19.41\%$. This indicates that the physics informed constraints uniformly improve pointwise MAE, RMSE and MAPE; while strengthening the model's overall predictive consistency and relative accuracy. Ablation results confirm that the Residual, Chronos, and Seasonality components provide the strongest contributions, while the GAT, Cross Attention and graph diffusion modules provide additional complementary improvements. 
    \begin{table}[H]
    \centering
    \caption{Ablation study of the proposed model.}
    \label{tab:ablation_study}
    \begin{tabular}{lccc}
    \hline
    \textbf{Model} & \textbf{MAE ($\mu$g/m$^3$)} & 
    \textbf{RMSE ($\mu$g/m$^3$)} & \textbf{MAPE (\%)} \\
    \hline
    Full model            & \textbf{1.7540} & \textbf{2.5262} & \textbf{19.18} \\
    w/o Chronos           & 1.9018 & 2.6824 & 21.76 \\
    w/o GAT               & 1.7838 & 2.5486 & 19.24 \\
    w/o Cross Attention   & 1.7734 & 2.5556 & 19.34 \\
    w/o Seasonality       & 1.8216 & 2.5899 & 19.54 \\
    w/o Graph Diffusion   & 1.7747 & 2.5582 & 19.33 \\
    w/o Residual          & 2.6927 & 3.8916 & 25.45 \\
    w/o Physics Loss      & 1.7629 & 2.5403 & 19.41 \\
    \hline
    \end{tabular}
    \end{table}

    \begin{table}[H]
    \centering
    \caption{Change in MAE relative to the full model. Positive values indicate degraded performance when the corresponding component is removed.}
    \label{tab:delta_mae}
    \begin{tabular}{lcc}
    \toprule
    \textbf{Ablation} & \boldmath$\Delta$MAE ($\mu$g/m$^3$) & 
    \textbf{Change (\%)} \\
    \midrule
    w/o Chronos          & $+0.1478$ & $+8.4\%$ \\
    w/o GAT              & $+0.0298$ & $+1.7\%$ \\
    w/o Cross Attention  & $+0.0194$ & $+1.1\%$ \\
    w/o Seasonality      & $+0.0676$ & $+3.9\%$ \\
    w/o Graph Diffusion  & $+0.0207$ & $+1.2\%$ \\
    w/o Residual         & $+0.9387$ & $+53.5\%$ \\
    w/o Physics Loss     & $+0.0089$ & $+0.5\%$ \\
    \bottomrule
    \end{tabular}
    \end{table}

\subsection{List of Symbols and Abbreviations}
\label{subsec:notation}

\begin{table}[H]
\centering
\caption{Notation used in the proposed methodology.}
\label{tab:notation}
\begin{tabular}{ll}
\hline
\textbf{Symbol} & \textbf{Description} \\
\hline
$N$ & Number of monitoring stations \\
$T$ & Historical context length (12 months) \\
$H$ & Forecasting horizon \\
$c_i(t)$ & Observed NO\(_2\) concentration at station $i$ \\
$x_i(t)$ & Log transformed NO\(_2\) concentration \\
$\mathbf{X}$ & Historical NO\(_2\) input matrix \\
$\mathcal{G}$ & Air quality monitoring station graph \\
$A$ & Weighted adjacency matrix \\
$D$ & Graph degree matrix \\
$L$ & Graph Laplacian \\
$\mathbf{H}^{T}$ & Temporal representation from Chronos \\
$\mathbf{H}^{G}$ & Spatial representation from GAT \\
$\mathbf{Q}$ & Cross attention query representation \\
$\mathbf{K}$ & Cross attention key representation \\
$\mathbf{V}$ & Cross attention value representation \\
$\mathbf{Z}$ & Fused temporal spatial representation \\
$\mathbf{r}$ & learnt residual correction \\
$\kappa$ & Effective graph diffusion coefficient \\
$\mathbf{s}(t)$ & Seasonal forcing vector \\
$\mathbf{c}^{\mathrm{phys}}$ & Physics based forecast \\
$\widehat{\mathbf{c}}$ & Final predicted NO\(_2\) concentration \\
$\mathcal{R}$ & Physics/PDE residual \\
$\mathcal{L}_{\mathrm{data}}$ & Data fitting loss \\
$\mathcal{L}_{\mathrm{PDE}}$ & Physics consistency loss \\
$\lambda$ & Physics loss weighting coefficient \\
\hline
\end{tabular}
\end{table}
\end{document}